\documentclass[conference,letterpaper,10pt]{IEEEtran}

\usepackage{amsmath,amssymb}
\usepackage{graphicx}
\usepackage{booktabs}
\usepackage{multirow}
\usepackage{array}
\usepackage{cite}
\usepackage[caption=false,font=footnotesize]{subfig}
\usepackage{url}
\usepackage{balance}

\title{A Differentiable Stabilization Layer for Blind Quadruped Stair Locomotion}

\author{%
\IEEEauthorblockN{Yuanzhuo Zhang$^{1}$, Tan Kai Noel Quah$^{2}$, Yuanshuo Zhang$^{3}$, Han Boon Siew, Li King Ho Holden$^{4,*}$}
\IEEEauthorblockA{School of Mechanical and Aerospace Engineering,
Nanyang Technological University, Singapore 639798\\
Email: YUANZHUO002@e.ntu.edu.sg, noel.quah@ntu.edu.sg, HoldenLi@ntu.edu.sg}
}

\begin{document}
\maketitle

\begin{abstract}
Blind quadruped locomotion has achieved strong robustness through reinforcement learning, but many existing policies rely on implicit latent representations whose physical meaning is difficult to inspect. During stair ascent, this makes it difficult to distinguish how the controller uses current foot contacts and anticipated changes in support. We present a differentiable structured stabilization framework that decomposes proprioceptive adaptation into temporal history encoding, interpretable contact-state abstraction, short-horizon stability prediction, and a latent-conditioned optimization layer. At deployment, the policy uses only proprioceptive observations, including body inertial measurements, joint states, velocity commands, and previous actions. During training, auxiliary losses supervise future contact and stability quantities, while the predicted latent parameterizes a constrained residual stabilization problem. Experiments in Isaac Lab and on a Unitree Go1 robot evaluate ascent of a single indoor staircase. The full controller achieves a success rate of 93.7\% and a contact prediction F1 score of 0.91. Adding the stabilization layer to the predictive controller increases success by 3.2 percentage points and reduces recovery time by 18.2\%.
\end{abstract}


\section{Introduction}
Quadruped robots are expected to traverse stairs, slopes, rough ground, and deformable outdoor terrain without losing balance. Early studies established foundational principles for dynamic legged locomotion, terrain interaction, and mobility over irregular ground~\cite{raibert1984hopping,saranli2001rhex,kalakrishnan2010quadruped,zucker2011rough}. Modern platforms such as ANYmal and MIT Cheetah have subsequently demonstrated highly dynamic behavior through advanced mechanical design and model-based control~\cite{hutter2016anymal,bledt2018cheetah3,dicarlo2018convexmpc}. Reinforcement learning (RL) has further enabled robust locomotion policies trained through large-scale simulated interaction and transferred to physical robots~\cite{hwangbo2019learning,lee2020learning,tan2018sim,haarnoja2019learning,peng2020learning}. Structured policy parameterizations and data-efficient learning have also improved the practicality of learning-based locomotion~\cite{iscen2018policies,yang2020data}.

Most learned controllers, however, describe terrain and robot--environment interaction through unconstrained latent vectors. Such representations can improve performance, but they offer limited insight into what is inferred from proprioceptive history. When a robot succeeds on a staircase, it is therefore difficult to determine whether the policy has learned contact timing and stability structure or has exploited simulator-specific regularities.

Blind locomotion makes this issue more important because the controller cannot observe the terrain before contact. Methods such as Rapid Motor Adaptation (RMA) infer hidden environmental properties from recent state--action history~\cite{kumar2021rma}, while DreamWaQ learns an implicit terrain-imagination representation for proprioceptive locomotion~\cite{nahrendra2023dreamwaq}. These approaches are effective, but their latent variables are not explicitly constrained to represent contact probability, slip risk, foot-clearance margin, or short-horizon instability.

This work asks whether a blind locomotion controller can climb stairs by learning a predictive and physically interpretable proprioceptive representation. We propose a structured pipeline in which a temporal encoder estimates explicit contact and stability quantities. The resulting latent then parameterizes a differentiable constrained stabilization layer. Our contributions are as follows.
\begin{itemize}
    \item We separate temporal history encoding, contact estimation, and short-horizon stability prediction.
    \item We use the predictive latent to set the costs and constraints of a differentiable stabilization layer.
    \item We evaluate indoor stair ascent in simulation and demonstrate the controller on a physical robot.
    \item We compare the contributions of contact estimation, short-horizon prediction, and stabilization through ablations.
\end{itemize}

\section{Related Work}
\subsection{Learning-Based and Blind Locomotion}
Training for sim-to-real transfer often combines large-scale simulation, dynamics randomization, and an asymmetric actor--critic architecture~\cite{peng2018sim,tobin2017domain,xie2020dynamics}. A proprioceptive policy can remain operational when cameras or depth sensors are degraded, but it must infer terrain interaction from body motion, joint response, contact timing, and action history. Online system identification, meta-reinforcement learning, and fast adaptation address this partial observability by estimating hidden environmental factors from recent interaction~\cite{yu2017preparing,kumar2021rma,yu2020fast,clavera2019learning,song2020rapidly}. Our method follows this proprioceptive setting but imposes explicit supervision on contact and stability variables instead of treating adaptation as an unconstrained embedding.

\subsection{Differentiable Structured Control}
Model predictive control, trajectory optimization, and local quadratic feedback expose physically meaningful costs, gains, and feasibility constraints~\cite{erez2012synthesis,tassa2014control,li2004iterative,neunert2016fast,gonzalez2011robust,boyd2008lqr,dicarlo2018convexmpc}. Differentiable optimization layers make it possible to include such structure inside an end-to-end trainable architecture. OptNet differentiates through quadratic programs (QPs)~\cite{amos2017optnet}, while differentiable \mbox{MPC} backpropagates through the optimal-control solution~\cite{amos2018differentiable}. Related work has also learned latent dynamics and deep predictive representations for control~\cite{lenz2015deepmpc,watter2015embed}. We use this principle to map a proprioceptively predicted latent into local stabilization costs and constraints, avoiding the requirement for a fully differentiable contact simulator.

\begin{figure*}[t]
    \centering
    \includegraphics[width=0.97\textwidth]{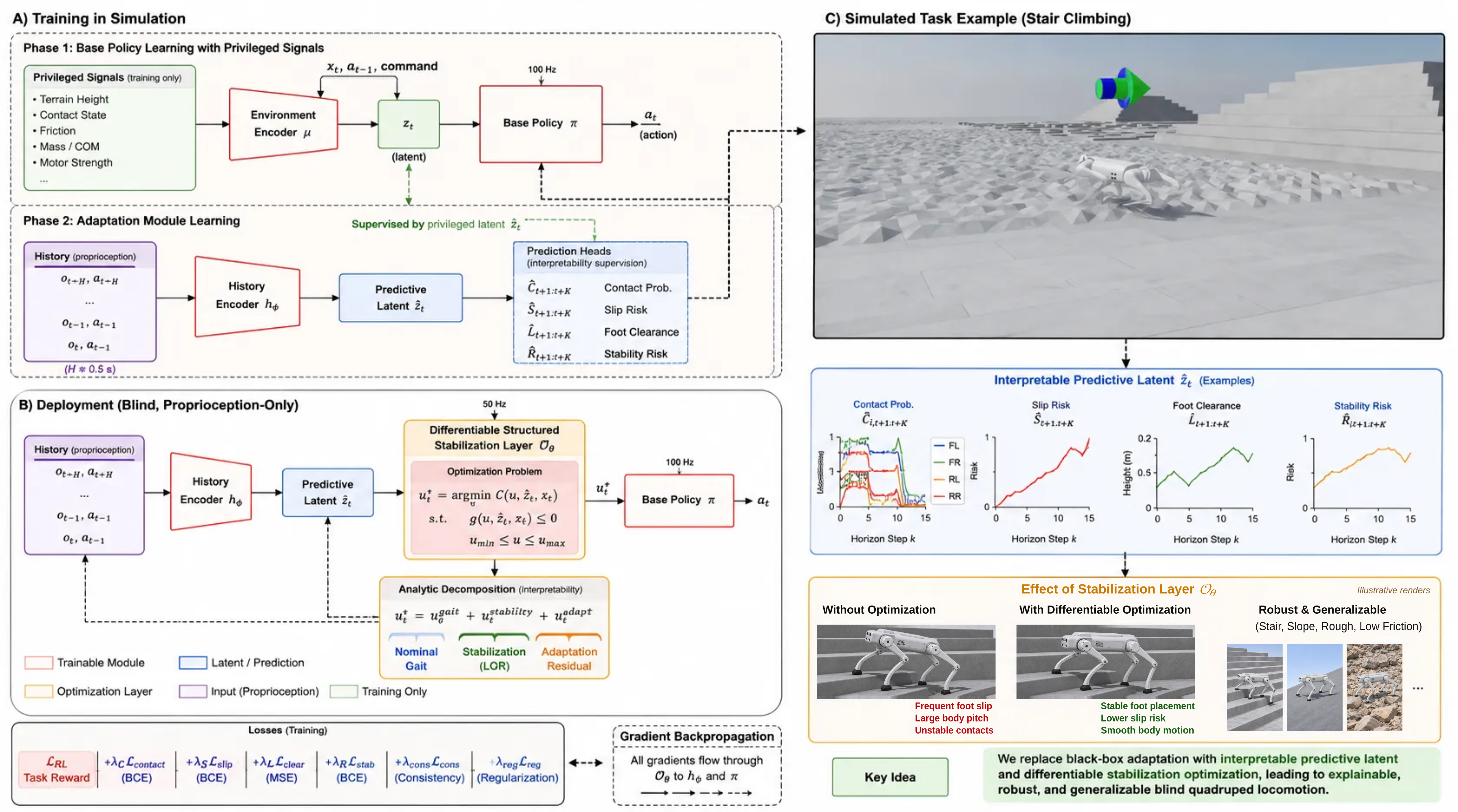}
    \caption{Overview of the proposed framework. During simulation training, privileged signals supervise a predictive proprioceptive latent. During deployment, only proprioceptive history is available. The latent parameterizes a differentiable structured stabilization layer, whose residual correction is an input to the base policy. The other terrain examples are illustrative. Only indoor stair ascent is evaluated.}
    \label{fig:framework}
\end{figure*}

\section{Method}
Figure~\ref{fig:framework} summarizes the training and deployment pipeline. The controller consists of a history encoder, an interpretable predictive representation, a differentiable stabilization layer, and an action policy.

\subsection{Proprioceptive History Encoding}
At time $t$, the deployable observation contains base angular velocity, projected gravity, joint position, joint velocity, commanded velocity, and previous action:
\begin{equation}
    \mathbf{o}_t=[\boldsymbol{\omega}_t,\mathbf{g}_t,\mathbf{q}_t,\dot{\mathbf{q}}_t,
    \mathbf{v}^{\mathrm{cmd}}_t,\mathbf{a}_{t-1}].
\end{equation}
For a history window $\mathcal{O}_t=\mathbf{o}_{t-H:t}$, a temporal encoder produces
\begin{equation}
    \mathbf{h}_t=f_{\theta}^{\mathrm{hist}}(\mathcal{O}_t),
\end{equation}
where $\mathbf{h}_t$ summarizes recent body motion, joint response, contact timing, and action history.

\subsection{Interpretable Contact and Stability Prediction}
Instead of using $\mathbf{h}_t$ directly as a black-box adaptation vector, the contact abstraction module estimates
\begin{equation}
\mathbf{e}_t=f_{\phi}^{\mathrm{contact}}(\mathbf{h}_t)
=[\mathbf{p}^{\mathrm{con}}_t,\boldsymbol{\tau}^{\mathrm{st}}_t,
\mathbf{r}^{\mathrm{imp}}_t,\mathbf{s}^{\mathrm{slip}}_t,
\mathbf{d}^{\mathrm{clr}}_t],
\end{equation}
where the terms represent foot-contact probability, stance duration, impact intensity, slip risk, and foot-clearance margin. A prediction head estimates contact and stability variables over a horizon of $K$ control steps:
\begin{equation}
    \hat{\mathbf{y}}_{t+1:t+K}=f_{\psi}^{\mathrm{pred}}(\mathbf{h}_t,\mathbf{e}_t).
\end{equation}
The predictive latent is then
\begin{equation}
    \mathbf{z}_t=f_{\eta}^{\mathrm{fus}}(\mathbf{h}_t,\mathbf{e}_t,
    \hat{\mathbf{y}}_{t+1:t+K}).
\end{equation}
The estimated and predicted quantities can be compared with simulator ground truth across gait phases. Individual coordinates of $\mathbf{z}_t$ need not correspond to terrain classes.

\subsection{Differentiable Structured Stabilization}
Around a nominal locomotion trajectory, let $\delta\mathbf{x}_t=\mathbf{x}_t-\mathbf{x}^{\mathrm{ref}}_t$. The local latent-conditioned dynamics are approximated as
\begin{equation}
\delta\mathbf{x}_{t+1}=\mathbf{A}_t(\mathbf{z}_t)\delta\mathbf{x}_t+
\mathbf{B}_t(\mathbf{z}_t)\delta\mathbf{u}_t+\boldsymbol{\epsilon}_t.
\end{equation}
The residual stabilizing correction is obtained from
\begin{align}
\delta\mathbf{u}_t^{\star}=\arg\min_{\delta\mathbf{u}_t}\;&
\tfrac{1}{2}\delta\mathbf{u}_t^{\top}\mathbf{H}(\mathbf{z}_t)
\delta\mathbf{u}_t+
\mathbf{g}(\mathbf{z}_t,\delta\mathbf{x}_t)^{\top}\delta\mathbf{u}_t \\
\text{s.t. }\;&\underline{\mathbf{u}}(\mathbf{z}_t)\leq\delta\mathbf{u}_t
\leq\overline{\mathbf{u}}(\mathbf{z}_t), \\
&\mathbf{G}(\mathbf{z}_t)\delta\mathbf{u}_t\leq\mathbf{h}(\mathbf{z}_t).
\end{align}
Predicted slip or pitch risk can increase the corresponding stabilization penalties, while contact confidence and actuator limits can tighten the feasible correction set. The final action is
\begin{equation}
    \mathbf{a}_t=\pi_{\alpha}(\mathbf{o}_t,\mathbf{z}_t,
    \delta\mathbf{u}_t^{\star}).
\end{equation}
We denote the QP solution by $\delta\mathbf{u}_t^{\star}=\mathcal{S}(\mathbf{z}_t,\delta\mathbf{x}_t)$. With a locally fixed active set and a nonsingular Karush--Kuhn--Tucker system, implicit differentiation propagates policy gradients through the correction to the predictive latent.

\subsection{Training Objective}
The policy is optimized with PPO~\cite{schulman2017ppo} and generalized advantage estimation~\cite{schulman2016gae}. The RL objective is augmented by predictive supervision:
\begin{equation}
\mathcal{L}=\mathcal{L}_{\mathrm{RL}}+\lambda_c\mathcal{L}_{\mathrm{contact}}+
\lambda_s\mathcal{L}_{\mathrm{stability}}+\lambda_z\mathcal{L}_{\mathrm{latent}},
\end{equation}
where
\begin{align}
\mathcal{L}_{\mathrm{contact}}&=\sum_{k=1}^{K}
\mathrm{BCE}(\hat{\mathbf{c}}_{t+k},\mathbf{c}_{t+k}),\\
\mathcal{L}_{\mathrm{stability}}&=\sum_{k=1}^{K}
\|\hat{\mathbf{r}}_{t+k}-\mathbf{r}_{t+k}\|_2^2.
\end{align}
Here $\mathbf{c}_{t+k}$ and $\mathbf{r}_{t+k}$ are the foot-contact and stability targets for the $k$th future control step. The overall inference chain is
$\mathcal{O}_t\rightarrow\mathbf{h}_t\rightarrow(\mathbf{e}_t,
\hat{\mathbf{y}})\rightarrow\mathbf{z}_t\rightarrow
\delta\mathbf{u}_t^{\star}\rightarrow\mathbf{a}_t$.

\section{Experimental Setup}
\subsection{Simulation and Randomization}
Experiments use the Unitree Go1 model in Isaac Lab. The policy receives no RGB, depth, or LiDAR input at deployment. Training terrains include flat ground, rough terrain, slopes, and stairs. Stair height, tread depth, width, friction, slope angle, payload, center-of-mass offset, motor strength, action delay, and sensor noise are randomized to reduce overfitting to a fixed geometry and to improve sim-to-real robustness.

Evaluation is limited to ascent of a single indoor staircase.

\subsection{Policy Interface and Training Protocol}
The Go1 has 12 actuated joints. The policy outputs joint-position offsets from a nominal standing configuration. Low-level proportional--derivative controllers track the resulting targets. During asymmetric actor--critic training, the actor receives the observation, the latent vector, and the QP correction in (10). The critic may also use terrain parameters, true body velocity, and ground-truth contacts during training.

\subsection{Baselines and Metrics}
We compare our controller with PPO without adaptation, a history-only policy, RMA-style adaptation, DreamWaQ-style implicit terrain imagination, and a reactive contact-aware policy. We report success and fall rates (\%), linear-velocity error, yaw-rate error, recovery time, and contact prediction F1. A dash indicates that the method has no reported contact score.

\begin{table}[t]
\caption{Indoor stair ascent tests.}
\label{tab:testsets}
\centering
\scriptsize
\setlength{\tabcolsep}{3pt}
\begin{tabular}{p{1.65cm}p{2.1cm}p{2.25cm}}
\toprule
Test & Condition & Purpose\\
\midrule
Stair ascent & Fixed geometry & Basic validation\\
Perturbed stairs & Pushes during ascent & Recovery evaluation\\
Indoor stairs & Physical staircase & Sim-to-real validation\\
\bottomrule
\end{tabular}
\end{table}

\subsection{Evaluation Protocol}
The tests in Table~\ref{tab:testsets} use the same staircase geometry. Pushes during ascent are used to evaluate recovery. A trial is counted as successful only when the robot completes the ascent without falling. Recovery time is measured from the disturbance to the return of stable command tracking, while contact F1 compares short-horizon predictions with simulator-derived foot-contact labels.

\begin{figure}[t]
    \centering
    \includegraphics[width=\columnwidth]{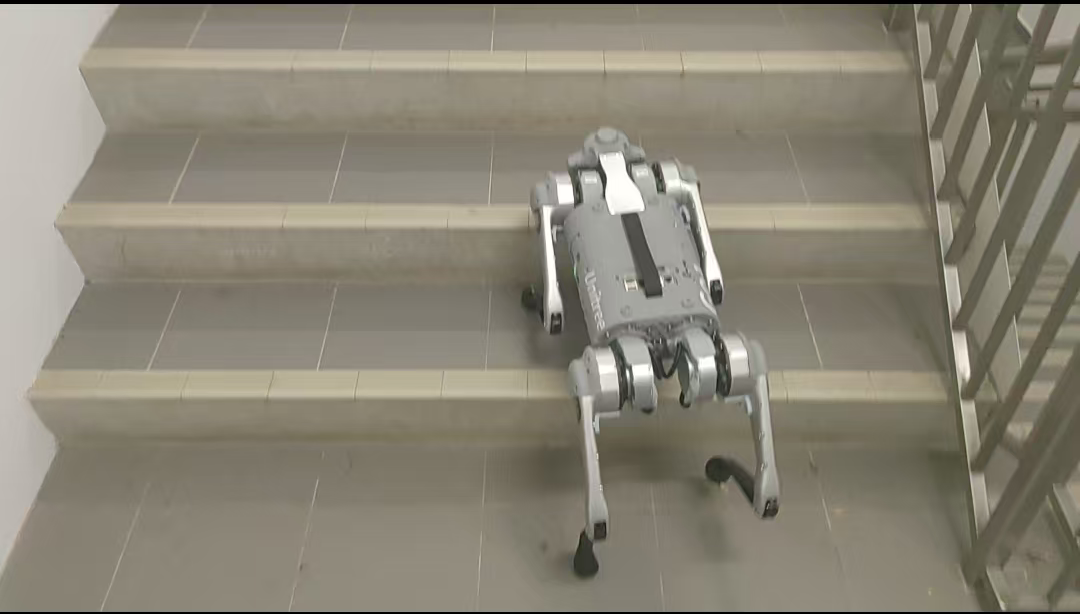}
    \caption{The Unitree Go1 climbs an indoor staircase using only
    proprioceptive feedback. Each step has a tread depth of
    $25\,\mathrm{cm}$ and a riser height of $15\,\mathrm{cm}$.}
    \label{fig:realworld}
\end{figure}

\subsection{Real-Robot Deployment}
We deploy the trained controller on the Unitree Go1 using the same observation vector as in simulation. Figure~\ref{fig:realworld} shows the robot stepping onto the staircase. The camera records the trial and supplies no input to the policy. The ascent sequence in Fig.~\ref{fig:stair_latent_analysis} shows the front legs reaching a higher tread while the hind feet remain on a lower surface.

\section{Results}
\subsection{Main Comparison}
Table~\ref{tab:main} compares the six controllers on the same staircase. The full controller completes 93.7\% of ascents, compared with 89.1\% for the reactive contact-aware policy and 87.6\% for DreamWaQ. Relative to DreamWaQ, the success rate increases by 6.1 percentage points and the fall rate decreases from 12.4\% to 6.3\%. The full controller also has the lowest linear-velocity and yaw-rate tracking errors and the highest contact F1 among methods reporting that metric.

\begin{table}[t]
\caption{Controller performance during indoor stair ascent.}
\label{tab:main}
\centering
\scriptsize
\setlength{\tabcolsep}{2.5pt}
\begin{tabular}{lcccccc}
\toprule
Method & Succ.$\uparrow$ & Fall$\downarrow$ & V.Err.$\downarrow$ & Y.Err.$\downarrow$ & Rec.$\downarrow$ & F1$\uparrow$\\
\midrule
PPO & 61.4 & 38.6 & .192 & .221 & 1.52 & --\\
History & 72.3 & 27.7 & .148 & .184 & 1.16 & --\\
RMA-style & 84.8 & 15.2 & .119 & .136 & .82 & .73\\
DreamWaQ & 87.6 & 12.4 & .107 & .121 & .75 & .79\\
Contact-aware & 89.1 & 10.9 & .102 & .114 & .70 & .83\\
\textbf{Ours} & \textbf{93.7} & \textbf{6.3} & \textbf{.086} & \textbf{.095} & \textbf{.54} & \textbf{.91}\\
\bottomrule
\end{tabular}
\end{table}

\subsection{Ablation Study}
Table~\ref{tab:ablation} separates the contributions of current contact estimation, future prediction, and the QP. Starting from 72.3\% success with history alone, the contact-only and prediction-only variants reach 82.1\% and 86.2\%, respectively. Combining the two modules raises success to 90.5\%. Adding the QP to this combination increases success by another 3.2 percentage points and raises contact F1 from 0.88 to 0.91.

\begin{table}[t]
\caption{Ablation of contact estimation (Con.), prediction (Pred.), and stabilization (QP).}
\label{tab:ablation}
\centering
\scriptsize
\setlength{\tabcolsep}{3pt}
\begin{tabular}{lccc|ccc}
\toprule
Variant & Con. & Pred. & QP & Succ.$\uparrow$ & Rec.$\downarrow$ & F1$\uparrow$\\
\midrule
History-only & -- & -- & -- & 72.3 & 1.16 & --\\
Contact only & \checkmark & -- & -- & 82.1 & .89 & .74\\
Prediction only & -- & \checkmark & -- & 86.2 & .78 & .81\\
Con.+Pred. & \checkmark & \checkmark & -- & 90.5 & .66 & .88\\
Full model & \checkmark & \checkmark & \checkmark & \textbf{93.7} & \textbf{.54} & \textbf{.91}\\
\bottomrule
\end{tabular}
\end{table}

\subsection{Interpretability}
\begin{figure*}[t]
    \centering

    \subfloat[]{%
        \includegraphics[
            width=0.235\textwidth,
            height=0.105\textheight
        ]{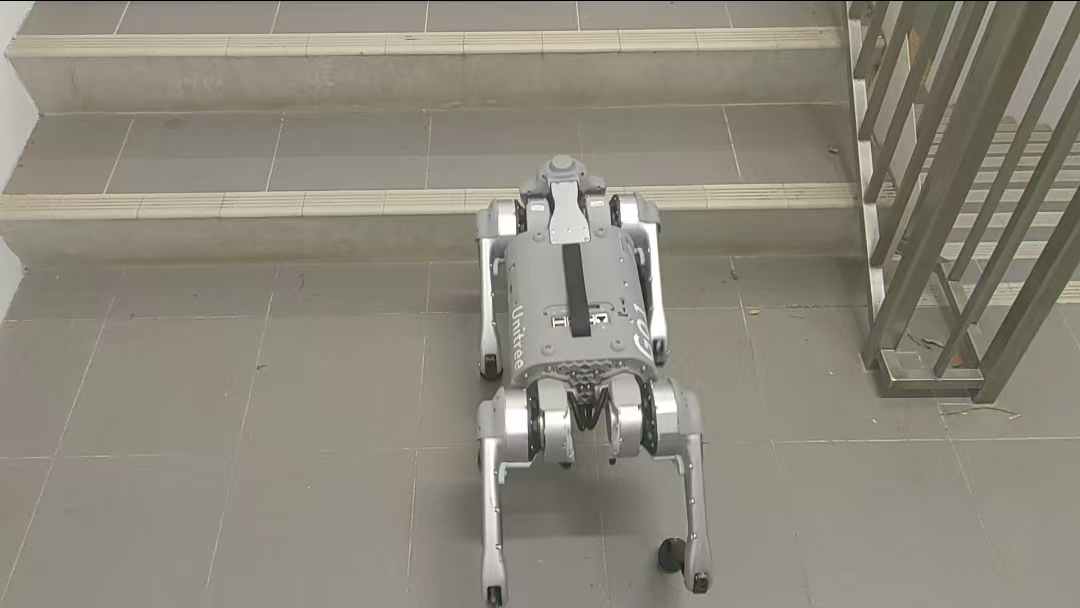}%
    }\hfill
    \subfloat[]{%
        \includegraphics[
            width=0.235\textwidth,
            height=0.105\textheight
        ]{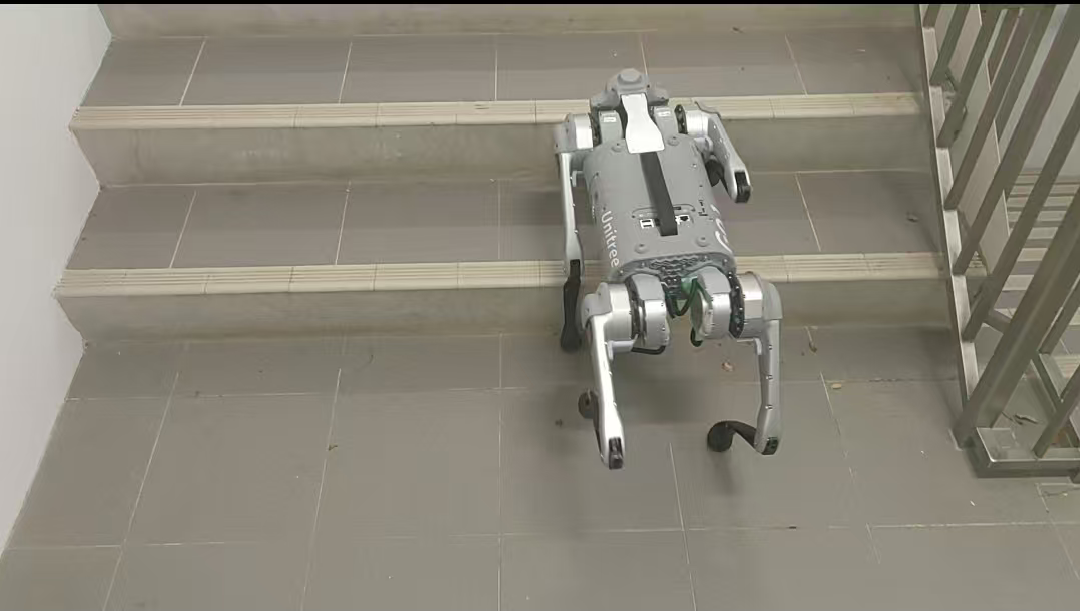}%
    }\hfill
    \subfloat[]{%
        \includegraphics[
            width=0.235\textwidth,
            height=0.105\textheight
        ]{up3.png}%
    }\hfill
    \subfloat[]{%
        \includegraphics[
            width=0.235\textwidth,
            height=0.105\textheight
        ]{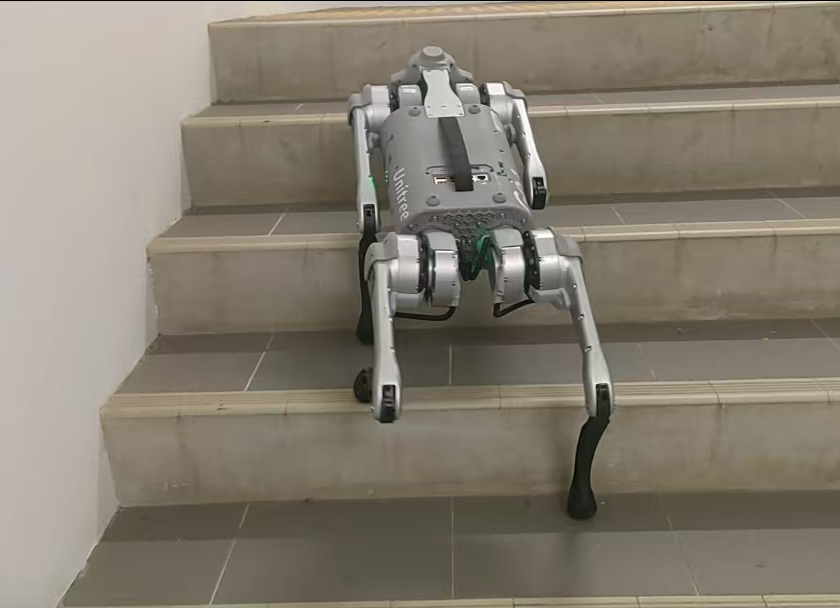}%
    }

    \vspace{1.5mm}

    \includegraphics[
        width=0.68\textwidth,
        keepaspectratio
    ]{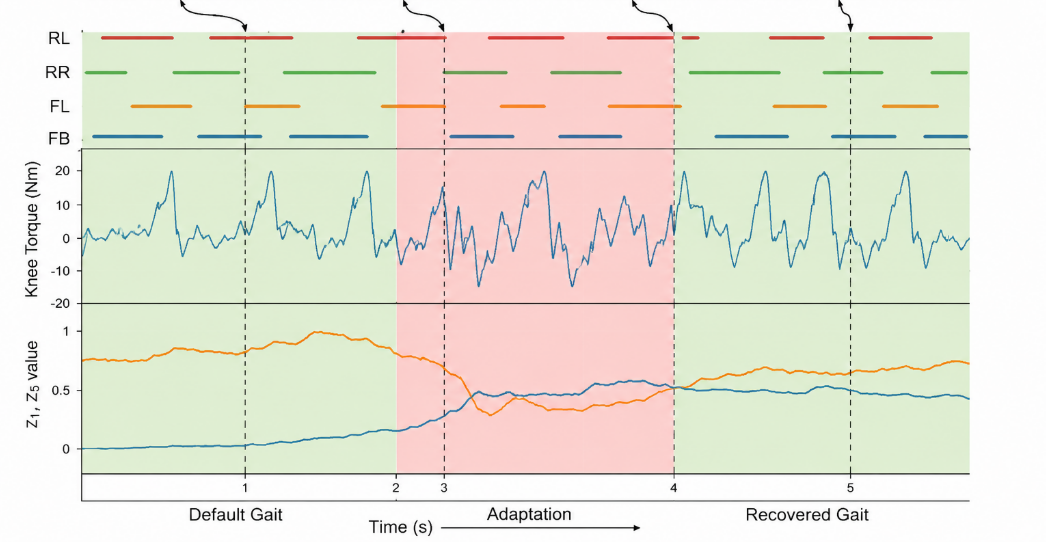}

    \caption{Go1 stair ascent and synchronized controller signals. The four frames show the approach, front-leg lift, support on different treads, and continued ascent. The traces show foot contacts, knee torque, and two latent coordinates ($z_1$ and $z_5$). The shaded central interval marks the transition in gait. The visualization follows the layout of Kumar et al.~\cite{kumar2021rma}.}
    \label{fig:stair_latent_analysis}
\end{figure*}

In Fig.~\ref{fig:stair_latent_analysis}, the knee torque peaks recur at regular intervals during the approach. As the feet move onto different treads, the torque profile becomes less regular and the two latent traces cross. The torque peaks then regain a more regular rhythm, while the latent values remain distinct from their initial levels. This pattern is consistent with a change in support during ascent. The traces alone do not identify either coordinate with a particular terrain type. The F1 scores in Tables~\ref{tab:main} and~\ref{tab:ablation} quantify agreement with foot-contact labels. Measuring prediction lead time requires comparing the forecast timestamp with the actual contact event.

\newpage
\subsection{Recovery Behavior}
The combined contact and prediction model resumes stable command tracking sooner after a push than either single-module variant (Table~\ref{tab:ablation}). Adding the QP to the combined model reduces recovery time by 18.2\%. Recovery time is 28.0\% shorter than for DreamWaQ (Table~\ref{tab:main}). The shaded interval in Fig.~\ref{fig:stair_latent_analysis} marks the gait transition as the robot begins climbing.

\section{Discussion}
During ascent, the front feet can reach a higher tread while the hind feet still support the body below. The contact module estimates which feet are currently in contact. The prediction module anticipates changes in support as a hind foot lifts. The stabilization layer uses the predictions to set the costs and constraints of a local correction. For example, a lower predicted contact probability can restrict a correction that relies on the unloading foot. The policy then receives the optimized correction through (10).

The method remains limited by blind observability. It cannot inspect terrain geometry before contact and therefore cannot replace long-horizon foothold planning. The short prediction horizon covers local changes in contact during stair ascent. Testing one staircase leaves performance on other step geometries unresolved. In addition, simulated contact labels may differ from physical contact because of actuator compliance, motor delay, foot wear, deformation, and friction uncertainty. Finally, the QP uses a local approximation of hybrid dynamics and may become inaccurate under severe impact or loss of support.

\section{Conclusion}
We presented a differentiable stabilization layer for blind quadruped stair ascent. The controller combines estimates of current foot contact with short-horizon predictions of future support. On the indoor staircase, the full model achieved 93.7\% success and a contact F1 of 0.91. Compared with the predictive variant without the QP, the full model improved success by 3.2 percentage points and reduced recovery time by 18.2\%. These findings apply to the staircase geometry evaluated here.

\section*{Acknowledgment}
This research is supported by the RIE2025 Industry Alignment Fund--Industry Collaboration Projects (IAF-ICP) under Grant No.~I2501E0041, administered by A*STAR. It is also supported by Schaeffler (Singapore) Pte.\ Ltd.\ and Nanyang Technological University, Singapore, through the Schaeffler--NTU Corporate Lab: Intelligent Mechatronics Hub.

\end{document}